%% file: main.tex
\documentclass[10pt,twocolumn,letterpaper]{article}

\usepackage[pagenumbers]{cvpr}

\input{preamble}

\definecolor{cvprblue}{rgb}{0.21,0.49,0.74}
\usepackage[pagebackref,breaklinks,colorlinks,allcolors=cvprblue]{hyperref}

\def\confName{CVPR}
\def\confYear{2027}

\title{RealArt: Bridging Generation and Reconstruction for Articulated 3D Objects}

\author{Yuxin Yao$^{1*}$ \qquad Ruining Li$^{2*}$ \qquad Hirokatsu Kataoka$^{2}$ \qquad Joan Lasenby$^{1}$ \qquad Shangzhe Wu$^{1}$\\[0.5em]
$^{1}$University of Cambridge \qquad $^{2}$University of Oxford\\[0.3em]
{\normalsize $^{*}$Equal contribution}\\[0.3em]
{\normalsize\url{https://yuxinyao620.github.io/RealArt/}}}

\begin{document}
\twocolumn[{%
\renewcommand\twocolumn[1][]{#1}%
\maketitle
\input{figures/fig_teaser}
}]
\input{sec/0_abstract}
\vspace{-0.5cm}
\input{sec/1_intro}
\input{sec/2_related_work}
\input{sec/3_preliminaries}
\input{sec/4_method}
\input{sec/5_experiments}
\input{sec/6_conclusion_discussion}
\section*{Acknowledgements}
This work was supported by Japan Science and Technology Agency (JST) as part of Adopting Sustainable Partnerships for Innovative Research Ecosystem (ASPIRE), Grant Number JPMJAP2518. We used ABCI 3.0 provided by AIST and AIST Solutions with support from ``ABCI 3.0 Development Acceleration Use''. This work is also supported by the UKRI AIRR programme (ID: u6ru).

{
    \small
    \bibliographystyle{ieeenat_fullname}
    \bibliography{main}
}

\end{document}

%% file: preamble.tex
\usepackage[T1]{fontenc}
\usepackage{fontawesome5}

\makeatletter
\renewcommand{\paragraph}{%
  \@startsection{paragraph}{4}{\z@}%
    {0.5em}
    {-1em}
    {\normalfont\normalsize\bfseries}}
\makeatother

\usepackage{stfloats}

%% file: figures/fig_teaser.tex
\begin{center}
\includegraphics[width=\linewidth]{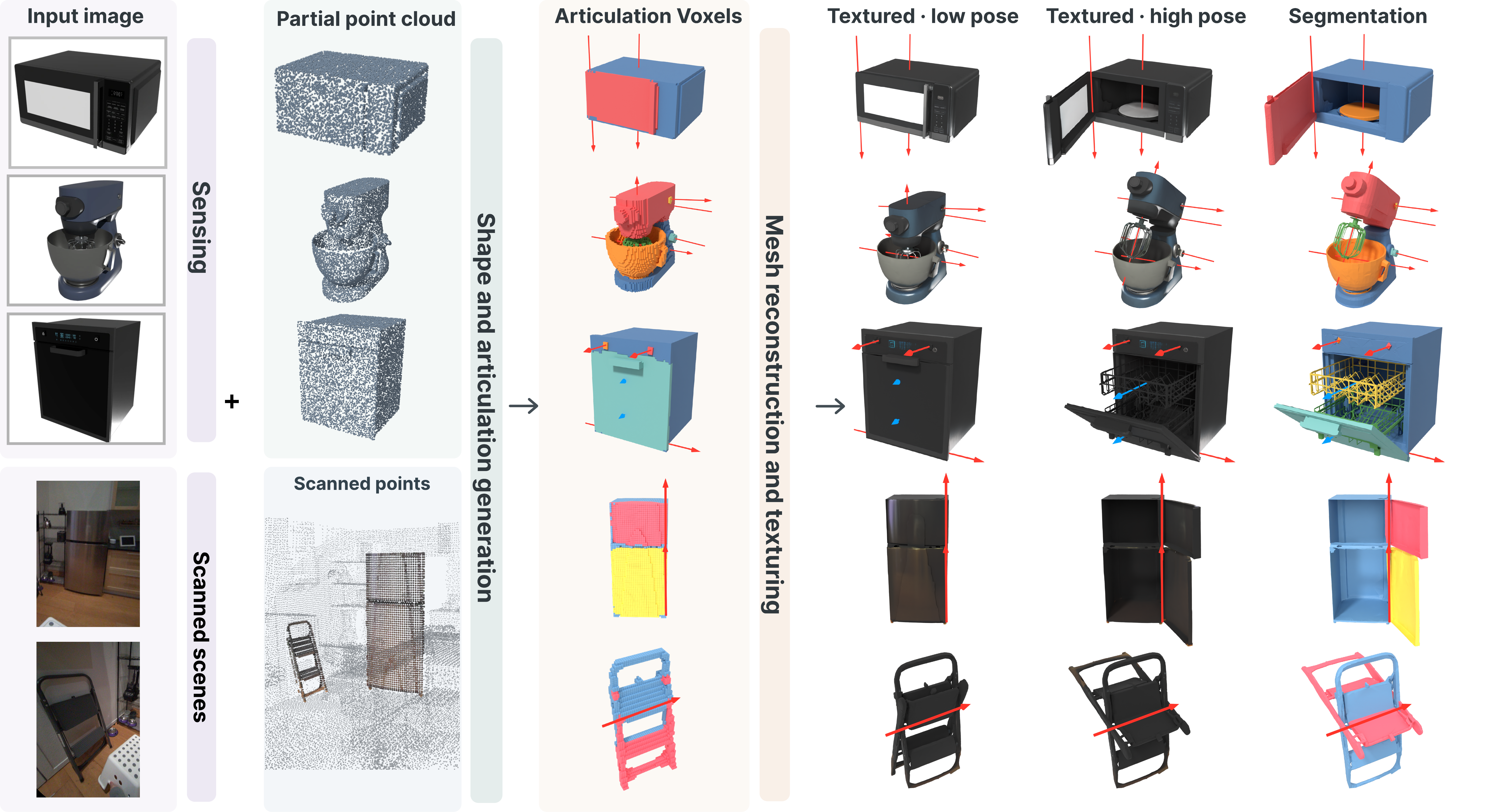}
\captionof{figure}{\textbf{RealArt} reconstructs articulated objects from a single image, a partial point cloud and a kinematic condition. The three examples are sourced from the Lightwheel Dataset~\cite{simready2025} with partial point clouds sampled from the ground-truth mesh.
The bottom two examples are extracted from a real indoor scene capture in the Aria Digital Twin (ADT) dataset~\cite{pan2023aria} with sparse point clouds obtained from 3D scans.
Our system reconstructs realistic 3D objects with accurate articulated parts.}
\label{fig:teaser}
\end{center}

%% file: sec/0_abstract.tex
\begin{abstract}

Reconstructing real-world articulated 3D objects is essential for robotics simulation, virtual reality, and embodied agents.
Recent works generate articulated objects from single or multiple images with either 3D generative models or coding agents.
However, faithful reconstruction requires recovering the observed object with its correct 3D extent together with its functional parts, and neither approach achieves both.
To bridge this gap between generation and reconstruction, we introduce RealArt, a model that takes an image, a partial point cloud from the same view, and a target kinematic condition (part names, connectivity, and optional point prompts). It applies a generative 3D prior to the observed point cloud, completing the unobserved parts while respecting the 3D observation, and generates an articulated 3D mesh that matches both the observed 3D extent and the specified kinematic parts.
The kinematic condition also lets users control which internal parts are generated. On the simulation-ready objects of Lightwheel, RealArt outperforms all compared methods in matching the observed 3D extent, while missing the fewest internal parts.
\end{abstract}

%% file: sec/1_intro.tex
\section{Introduction}
\label{sec:intro}

Simulation, robot learning and virtual reality rely on digital twins of real articulated objects such as ovens, dishwashers and cabinets. To be useful, such a twin object must match the real object in shape and size, and contain all of its functional parts, including those that are hidden from view, such as the racks inside a dishwasher (\cref{fig:teaser}). Recent work has made rapid progress on generating articulated objects from single or multi-view images with pretrained generative models or coding agents. Although generated assets help to scale up training data, realistic articulated data remains scarce and labor-intensive to create, especially together with its functional parts.

Existing articulated generation and reconstruction methods, such as ArtLLM~\cite{wang2026artllm}, PhysForge~\cite{yang2026physforge}, and URDF-Anything+~\cite{wu2026urdfanythingplus}, largely rely on image-conditioned per-part generation, often built upon TRELLIS~\cite{xiang2025structured}. However, image-based generation alone may produce plausible but inaccurate geometry. Moreover, unobserved parts may be omitted or generated in ways that are inconsistent with the object's intended function. For reconstructing real-world objects into simulation-ready assets, accurate geometry and fully functional articulated parts are essential. That requires the reconstructed objects to have the correct object scale and complete internal structures.
In contrast, coding agents~\cite{zhou2026articraft} write the complete kinematic structure of the object, including its hidden parts, by synthesizing it from scratch. The result is not aligned with the observed object because it lacks 3D references. Methods that articulate an existing mesh~\cite{li2026instructparticulate} inherit the missing interiors of their input mesh.

Our key observation is that additional inputs using point clouds and kinematic conditions help close the gap between generated and real objects. The partial point cloud helps anchor the generated object to its true 3D extent. The kinematic condition provides the information about the functional parts, both those visible and those invisible in the image. Existing articulated object generators seldom take point clouds as input, even though they are easy to obtain with existing depth map estimation tools~\cite{wang2026vggt,wang2026vggtomega,lin2025depth}.

Motivated by ReconViaGen~\cite{chang2025reconviagen}, RealArt introduces partial point clouds as an additional condition to better constrain the generated shape of the observed object. We also provide a kinematic condition, including part names and kinematic structures, to guide the generation of specific parts. This is particularly useful for objects with complex articulation structures. By incorporating partial point clouds and kinematic conditions, we improve the geometric accuracy and articulation of the generated articulated objects (\cref{sec:experiments}). Both conditions are practical to obtain. The point cloud can come from a depth sensor or a feed-forward reconstruction model~\cite{wang2026vggt,wang2026vggtomega}, and the kinematic condition from a user or a vision-language model.

Following OmniPart~\cite{yang2025omnipart} and FullPart~\cite{ding2026fullpart}, we further integrate articulation into the geometry representation by extending the sparse-structure decoder of TRELLIS to jointly predict per-voxel segmentation and articulation parameters, enabling geometry, segmentation, and articulation to be learned together. We then finetune the voxel generator of FullPart as a coarse-to-fine upsampler that refines each coarse part into a detailed, textured part mesh. To make the hidden parts controllable, we train the conditional coarse structure generator with parts that are hidden in the sampled view removed from both the kinematic condition and the target, so that the condition guides which hidden parts are generated.

On the simulation-ready articulated objects of Lightwheel~\cite{simready2025}, RealArt outperforms all compared methods in matching the observed 3D extent, misses only one of the 405 invisible ground-truth parts, and remains better than all image-only methods even when every condition is predicted from the image.

Our contributions are as follows:
\begin{itemize}
\item We reconstruct articulated objects from a single image by conditioning generation on a partial point cloud and a kinematic condition, so that the reconstruction matches the observed 3D extent and contains the specified parts.
\item We extend the sparse-structure decoder to jointly predict per-voxel part segmentation and articulation.
\item We complete the reconstruction with parts invisible in the input image, including internal ones, and introduce an evaluation protocol with the Missing and PS-CD metrics.
\end{itemize}

%% file: sec/2_related_work.tex
\section{Related work}
\label{sec:related-work}

\paragraph{3D object generation.}
We first review methods that create 3D objects from images, ranging from multi-view reconstruction to single-image generation~\cite{mildenhall2021nerf,kerbl20233d,xiang2025structured,xiang2026native,zhao2025hunyuan3d,li2025triposg,yang2025omnipart,ding2026fullpart,lin2026partcrafter,yang2026holopart,yan2025x,chang2025reconviagen,Xia_2026_CVPR}. NeRF~\cite{mildenhall2021nerf} and 3D Gaussian Splatting~\cite{kerbl20233d} reconstruct objects from many calibrated views but cannot generate unobserved regions. Native 3D generators remove this restriction by learning a shape prior, so that a single image suffices for a complete object~\cite{xiang2025structured,xiang2026native,zhao2025hunyuan3d,li2025triposg}, with TRELLIS.2~\cite{xiang2026native} improving on the structured latents of TRELLIS~\cite{xiang2025structured} with compact O-Voxels. Part-aware generators~\cite{yang2025omnipart,ding2026fullpart,yang2026holopart,yan2025x,lin2026partcrafter} build on these priors to output the geometry of each part. OmniPart~\cite{yang2025omnipart}, FullPart~\cite{ding2026fullpart} and PartCrafter~\cite{lin2026partcrafter} generate parts from an image, while HoloPart~\cite{yang2026holopart} and X-Part~\cite{yan2025x} decompose a given shape. Since one image does not determine the 3D extent, these static generations are plausible rather than aligned, which ReconViaGen~\cite{chang2025reconviagen} and Points-to-3D~\cite{Xia_2026_CVPR} address by conditioning generation on observed geometry. RealArt follows this point-cloud conditioning, but extends it to articulated objects whose parts, including hidden ones, are given by a kinematic condition.

\paragraph{Articulated object reconstruction.}
Articulation reconstruction methods estimate the parts and joints of an object from given 3D geometry, such as a mesh, a point cloud or observations of several articulation states~\cite{liu2023paris,song2024reacto,chen2025freeart3d,mandi2025real2code,qiu2025articulate,li2026particulate,li2026instructparticulate,wang2026artllm,qu2026famos,li2026urdf,wang2026artic,liu2025videoartgs,dai2026freeartgs}. Early methods optimize each object from dense multi-view observations~\cite{liu2023paris,song2024reacto,chen2025freeart3d} or describe it as code~\cite{mandi2025real2code}, which scales poorly to new objects. Given a static mesh, Articulate AnyMesh~\cite{qiu2025articulate}, Particulate~\cite{li2026particulate} and Instruct-Particulate~\cite{li2026instructparticulate} predict its parts and joints, the latter controlling the part granularity with part names and point prompts, and ArtLLM~\cite{wang2026artllm} does so from a point cloud sampled from the mesh with a finetuned 3D language model. These methods build on data-driven 3D part segmentation~\cite{liu2023partslip,yang2024sampart3d,liu2025partfield}. Instead of a complete mesh, FAMOS~\cite{qu2026famos} and URDF-Anything~\cite{li2026urdf} work on a captured point cloud, while Artic-O~\cite{wang2026artic}, VideoArtGS~\cite{liu2025videoartgs} and FreeArtGS~\cite{dai2026freeartgs} reconstruct objects from views or videos of several articulation states. Because these methods segment the geometry they receive, they cannot recover parts that the input lacks, such as the interior of a generated mesh.

\paragraph{Articulated object generation.}
Articulated object generation methods avoid this dependence on a given mesh or point cloud by synthesizing the whole articulated object, including its geometry, from an image or text~\cite{lei2023nap,chen2024urdformer,cao2025physx3d,wu2025dipo,li2024dragapart,li2024puppetmaster,lu2025dreamart,liusingapo,liu2026pact,physxanything,wu2026urdfanythingplus,yang2026physforge,luo2025physpart,zhou2026articraft}. Early feed-forward models~\cite{lei2023nap,chen2024urdformer,cao2025physx3d,wu2025dipo} are trained on small articulated datasets, and several works therefore use video or image foundation models as motion priors~\cite{li2024dragapart,li2024puppetmaster,lu2025dreamart}. SINGAPO~\cite{liusingapo}, PAct~\cite{liu2026pact}, PhysX-Anything~\cite{physxanything} and URDF-Anything+~\cite{wu2026urdfanythingplus} generate the object from a single image, PhysForge~\cite{yang2026physforge} first plans materials and kinematics with a finetuned vision-language model, PhysPart~\cite{luo2025physpart} generates a missing part of a given object, and the coding agent Articraft~\cite{zhou2026articraft} writes the object as a program. They produce complete functional parts, but since the geometry is synthesized rather than observed, its size and shape are not tied to the real object. RealArt combines both strengths where it generates the complete object, including the hidden parts in the kinematic condition, while the partial point cloud aligns it with the observation.

%% file: sec/3_preliminaries.tex
\section{Preliminaries}
\label{sec:preliminaries}
\subsection{TRELLIS}
\label{sec:prelim_trellis}
TRELLIS~\cite{xiang2025structured} generates 3D assets from a single image and/or a text prompt, providing a pretrained prior for geometry and appearance. Multiple per-part generation methods are built upon TRELLIS, \eg OmniPart~\cite{yang2025omnipart} and FullPart~\cite{ding2026fullpart}, which shows that it provides sufficient prior knowledge for per-part generation. We therefore adopt TRELLIS as the backbone of our model. It generates a coarse sparse structure and then detailed geometry and appearance.

\paragraph{Coarse sparse structure generation.}
The first stage generates a binary occupancy grid, \ie voxels, $\mathbf{V}\in\{0,1\}^{64\times64\times64}$ describing the coarse object geometry. A variational autoencoder compresses this grid into a lower-resolution sparse-structure latent $\mathbf{z}$. Conditioned on image or text features, a rectified-flow model generates $\mathbf{z}$ from noise, and the VAE decoder maps it back to the occupancy grid. Although the grid lacks fine surface details, it captures the overall arrangement of the object. TRELLIS only generates holistic voxels, without segmentation.

\paragraph{Fine {geometry and appearance generation.}}
After obtaining the voxels, TRELLIS generates the fine-grained geometry and appearance of the object. It adopts a structured latent representation (SLat) for appearance. Similar to the first stage, another rectified-flow model is used to denoise the SLat, which is then decoded into a mesh with appearance via the corresponding decoder. The generated mesh has higher quality and more details than the voxels.

\subsection{FullPart}
\label{sec:prelim_fullpart}

Various per-part generation models are currently built upon TRELLIS~\cite{yang2025omnipart,ding2026fullpart}. FullPart~\cite{ding2026fullpart} provides a strong prior for per-part generation, which is crucial for our pipeline. FullPart~\cite{ding2026fullpart} generates the per-part high-resolution voxels by finetuning the sparse structure generation stage of TRELLIS, given the bounding box of each part as the condition. With its finetuned mesh generation stage, FullPart can generate high-quality per-part meshes with appearance. We further finetune FullPart on our dataset to adapt it to our task.

%% file: sec/4_method.tex
\section{Method}
\input{figures/fig_pipeline}
\label{sec:method}
\subsection{Problem definition}
\label{sec:method_def}
Given an RGB image $\mathbf{I}\in\mathbb{R}^{H\times W\times3}$, a partial point cloud $\mathbf{P}=\{\mathbf{p}_n\in\mathbb{R}^3\}_{n=1}^{N}$ of the surface observed in $\mathbf{I}$, and a kinematic condition $\mathbf{K}$, our goal is to reconstruct a 3D articulated object. The kinematic condition describes the $L$ rigid parts to be generated, including their names $\{n_k\}_{k=1}^{L}$, their parent-child hierarchy given as a directed tree $\mathcal{T}=\{(p_e,c_e)\}_{e=1}^{L-1}$, where $p_e$ and $c_e$ index the parent and child parts of joint $e$, and optional point prompts $\mathbf{x}_k\in\mathbb{R}^3$ on the visible surface of part $k$:
\begin{equation}
\mathbf{K}=\left(\mathcal{T},\,\{(n_k,\mathbf{x}_k)\}_{k=1}^{L}\right).
\label{eq:kinematic_condition}
\end{equation}

We output the articulated object as a set of per-part meshes $\{M_k\}_{k=1}^{L}$ together with one joint per tree edge. Each joint is parameterized by its type $\tau_e\in\{\text{revolute},\text{prismatic},\text{fixed}\}$, axis, and motion range $[\theta_e^{-},\theta_e^{+}]$. Following Instruct-Particulate~\cite{li2026instructparticulate}, a revolute axis is represented as a Pl\"ucker line $\mathbf{j}_e\in\mathbb{R}^6$, whereas a prismatic joint is represented by its unit direction $\mathbf{a}_e\in\mathbb{S}^2$ alone, since a translation does not depend on where the axis lies. This representation is directly exportable as a URDF.

As shown in \cref{fig:pipeline}, RealArt runs in three stages that are trained separately. First, the conditional coarse structure generator produces the $64^3$ voxels of the whole object from the image $\mathbf{I}$, the partial point cloud $\mathbf{P}$ and the part names (\cref{sec:method_voxelgen}). Then, the articulated voxel decoder segments these voxels into the requested parts and predicts their joints (\cref{sec:method_decoder}). Finally, a coarse-to-fine upsampler, finetuned from FullPart~\cite{ding2026fullpart}, regenerates each coarse part at a higher resolution and turns it into a textured mesh with the pretrained FullPart weights, and the parts are assembled with the predicted joints into the articulated object (\cref{sec:method_connector}).

\subsection{Conditional coarse structure generator}
\label{sec:method_voxelgen}
We finetune the pretrained rectified-flow transformer of TRELLIS~\cite{xiang2025structured} to generate the sparse-structure latent $\mathbf{z}\in\mathbb{R}^{8\times16^3}$ under two additional conditions, modeling $p(\mathbf{z}\mid\mathbf{I},\mathbf{P},\{n_k\})$. The partial point cloud $\mathbf{P}$ constrains the observed shape and scale of the object, and the part names $\{n_k\}$ control which parts are generated.
\paragraph{Partial geometry condition.}
We convert the partially observed points into the corresponding voxel observation mask $\mathbf{M}\in\{0,1\}^{64^3}$ and encode it with the pretrained sparse-structure VAE into a partial latent, $\mathbf{z}_{\mathrm{vis}}\in\mathbb{R}^{8\times16^3}$, which we keep only in the observed cells. We also downsample $\mathbf{M}$ to the $16^3$ grid, as its mean-pooled coverage $\bar{\mathbf{m}}$ and by space-to-depth into 64 channels, $\mathrm{s2d}(\mathbf{M})$. The partial condition $\mathbf{c}_{\mathrm{P}}=[\mathbf{z}_{\mathrm{vis}};\bar{\mathbf{m}};\mathrm{s2d}(\mathbf{M})]\in\mathbb{R}^{73\times16^3}$ is thus aligned cell by cell with the noisy latent $\mathbf{z}_t$, where the latent places the observation in the space of the generator, while the two masks record where and exactly what was observed. It is added to the input tokens as $\mathbf{h}^{0} = W_{\mathrm{in}}\,\mathbf{z}_t + W_{\mathrm{P}}\,\mathbf{c}_{\mathrm{P}}$.

\paragraph{Kinematic name condition.}
Each part name $n_k$ is embedded with a frozen CLIP~\cite{radford2021learning} text encoder and projected into a part token. Two self-attention blocks over the part tokens allow the part names of the object to attend to each other, producing the part tokens $\mathbf{E}_{\ell}\in\mathbb{R}^{L\times1024}$. Every flow block then receives a new, decoupled cross-attention branch to these tokens, placed after the image cross-attention:
\begin{equation}
\mathbf{h} \leftarrow \mathbf{h} + W_{\mathrm{o}}\,\mathrm{CrossAttn}(\mathbf{h},\mathbf{E}_{\ell}), \qquad W_{\mathrm{o}}\leftarrow\mathbf{0}\ \text{at init.}
\label{eq:name_xattn}
\end{equation}

\paragraph{Training objective.}
We build upon the rectified-flow objective of TRELLIS. With target latent $\mathbf{z}_0$, noise $\boldsymbol{\epsilon}$, and $\mathbf{z}_t=(1-t)\mathbf{z}_0+t\boldsymbol{\epsilon}$, the model regresses the velocity $\hat{v}=\boldsymbol{\epsilon}-\mathbf{z}_0$. Interior parts occupy only a few latent cells, so their error is diluted by the rest of the object. We therefore add an interior term over the set $\Omega$ of cells covered by parts hidden in the sampled view:
\begin{equation}
\begin{split}
\mathcal{L}_{\mathrm{vox}} &= \big\|v_\theta(\mathbf{z}_t,t,\mathbf{c})-\hat{v}\big\|_2^2 \\
&+ \frac{\lambda_{\mathrm{interior}}}{|\Omega|}\sum_{i\in\Omega}\big\|v_\theta(\mathbf{z}_t,t,\mathbf{c})_i-\hat{v}_i\big\|_2^2
\end{split}
\label{eq:gen_loss}
\end{equation}

where $\mathbf{c}$ denotes the conditions and the interior term is applied only when the part names are given.

\subsection{Articulated voxel decoder}
\label{sec:method_decoder}
After the sparse-structure latent is predicted, we apply the articulated voxel decoder to obtain the coarse voxels, the per-voxel segmentation labels, and the joint articulation parameters.
We design it following the sparse-structure decoder from TRELLIS and the structure of Instruct-Particulate~\cite{li2026instructparticulate}. We form voxel queries on a $16^3$ grid that are conditioned on point, part, and image tokens, cross-attending to the conditions in a bidirectional manner.

\paragraph{Conditional articulated voxel decoder.}
We build the decoder on the pretrained layers of the TRELLIS sparse-structure decoder, whose intermediate feature $\mathbf{h}_{\mathrm{dec}}\in\mathbb{R}^{32\times64^3}$ serves as the per-voxel feature, and downsample it to initial voxel queries $\tilde{\mathbf{Q}}^{0}$ on a $16^3$ grid. The conditions are encoded as tokens, where the point tokens $\mathbf{Z}^{\mathrm{P}}$ are from the coordinates and PartField~\cite{liu2025partfield} features of $\mathbf{P}$, the part tokens $\tilde{\mathbf{L}}^{0}$ are from the CLIP name embedding, hierarchy and optional point prompt of each part, and the image tokens $\mathbf{Z}^{\mathrm{I}}$ are from DINOv3~\cite{simeoni2025dinov3}. At the $16^3$ bottleneck, $B=3$ blocks pass information in both directions. The part tokens first gather information about their absolute position from the voxel queries, point and image tokens, and the voxel queries then read the updated part tokens together with the point and image tokens. The queries are then upsampled to $64^3$, where all outputs are predicted per occupied voxel. The attention details are in the supplementary material.

\paragraph{Part-conditioned segmentation.}
For per-voxel part segmentation, we predict a pairwise score between each voxel and each requested part, where each part token is concatenated with the encoding of its parent part, and a segmentation pair decoder predicts a logit for every occupied voxel and part. The output columns therefore follow whatever parts the user supplies. A presence head additionally predicts whether each requested part exists in the shape, so that a requested but missing part does not silently take over voxels.
Also, to resolve ambiguous part names for the repeated internal parts in the same object (\eg drawers, racks), we rescore such siblings sequentially. Each part receives a projected history formed by pooling voxel features already claimed by preceding siblings, which helps distinguish them. Details are in the supplementary material.

\paragraph{Articulation parameter prediction.}
We follow the over-parameterization of Instruct-Particulate~\cite{li2026instructparticulate} and let every voxel vote for the articulation parameters of its part. A joint decoder combines the feature of each occupied voxel with the part hierarchy and a learned embedding per motion type, and predicts 15 values, including the closest point on the joint axis, the voxel's positions at the lower, half-way and upper motion limits, and the axis direction. We aggregate the votes into one axis and motion range $[\theta_e^-,\theta_e^+]$ per joint.

\paragraph{Training objective.}
The articulated voxel decoder is trained with
\begin{equation}
\begin{aligned}
\mathcal{L}_{\mathrm{dec}} = \lambda_{\mathrm{seg}}\mathcal{L}_{\mathrm{seg}} + \lambda_{\mathrm{pr}}\mathcal{L}_{\mathrm{pr}}+\lambda_{\mathrm{pres}}\mathcal{L}_{\mathrm{pres}} + \lambda_{\mathrm{art}}\mathcal{L}_{\mathrm{art}},
\end{aligned}
\label{eq:dec_loss}
\end{equation}
where $\mathcal{L}_{\mathrm{seg}}$ combines a part-balanced cross-entropy, which up-weights the voxels around each point prompt, and a Dice loss over the occupied voxels, $\mathcal{L}_{\mathrm{pr}}$ penalizes predictions beyond the part's extent from each point prompt, $\mathcal{L}_{\mathrm{pres}}$ penalizes requested parts that receive no voxel, and $\mathcal{L}_{\mathrm{art}}$ supervises the joint type, the per-voxel axis and limit positions, and the read-out motion range. Details are in the supplementary material.

\subsection{Coarse-to-fine upsampler}
\label{sec:method_connector}
Since small parts such as knobs and handles span only a few voxels of the coarse grid, the upsampler regenerates each part as a $64^3$ grid inside its own bounding box. It builds on FullPart (\cref{sec:prelim_fullpart}), where we finetune its first stage to follow our coarse prediction, conditioned on the coarse occupancy and the predicted joint of each part, and pass the refined part grids to the pretrained FullPart second stage to obtain textured part meshes, which are assembled with the predicted joints into the articulated object. The finetuning details are given in the supplementary material.

%% file: figures/fig_pipeline.tex
\begin{figure*}[t]
\centering
\includegraphics[width=\linewidth]{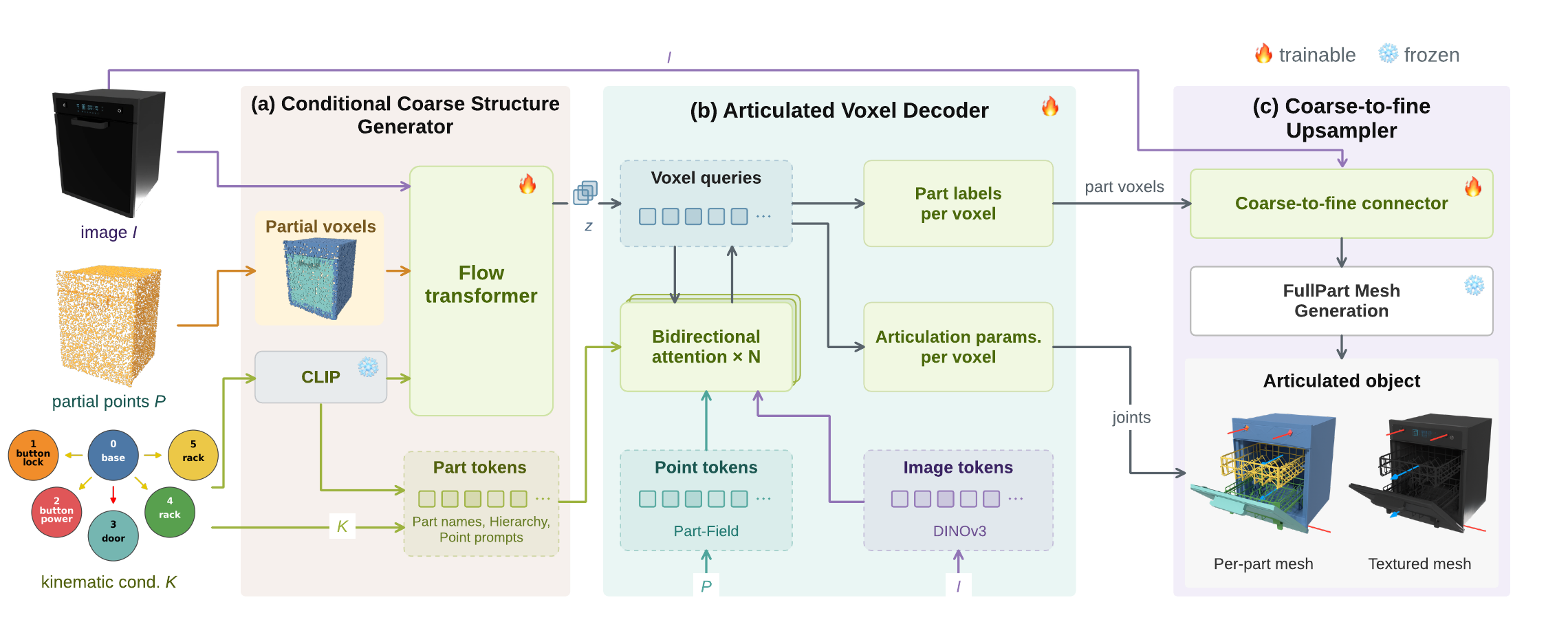}
\caption{\textbf{Overview of RealArt.} (a)~The conditional coarse structure generator generates the sparse-structure latent $\mathbf{z}$ of the whole object from the image $\mathbf{I}$, the partial point cloud $\mathbf{P}$ and the kinematic condition $\mathbf{K}$. (b)~The articulated voxel decoder exchanges information between voxel queries on a $16^3$ grid and the part, image and point tokens, and predicts the part label and articulation parameters of every occupied $64^3$ voxel. (c)~The coarse-to-fine upsampler refines each coarse part, FullPart stage~2 turns it into a textured part mesh, and the parts are assembled with the predicted joints into the articulated object.}
\label{fig:pipeline}
\vspace{-0.5cm}
\end{figure*}

%% file: sec/5_experiments.tex
\section{Experiments}
\label{sec:experiments}
Our experiments address three questions, namely (1)~how the articulated objects reconstructed by RealArt compare with those of existing methods, (2)~how plausible the generated parts are, in particular those that are not visible in the input image, and (3)~whether the partial point cloud and the kinematic condition help the reconstruction and enable controllable generation of the object.

\subsection{Experimental setup}
\label{sec:experimental_setup}

All three stages are trained on NVIDIA H200 GPUs, and the training details are given in the supplementary material.

\paragraph{Data preparation.}
Training objects come from PartNet-Mobility~\cite{xiang2020sapien}, GR-Scenes~\cite{grutopia}, Articraft~\cite{zhou2026articraft} and HY3D~\cite{hunyuan3d2026hy3dbench}.
We convert each object from its URDF or USD description into a single normalized mesh in a Z-up frame, with a kinematic label that contains the part names, the hierarchy, and the motion type, axis and range of each joint, following Instruct-Particulate~\cite{li2026instructparticulate}. Part names are short descriptions, usually a single word such as ``base'', ``drawer'' or ``rack'', to which we add a position such as ``upper'' or ``lower'' when several parts share the same name.
For each object, we render perspective images and obtain the partial point cloud of each view by sampling its visible surface. Each occupied voxel stores the labels of the parts it contains. Because the voxels are coarse, one voxel may hold up to three labels.
To make the generator controllable through the part names, we remove parts that are invisible in the sampled view on the fly, where these parts and their kinematic subtrees are deleted from both the kinematic condition and the target sparse structure latent in training, while the image and the partial point cloud stay unchanged. This strengthens the kinematic control over unseen parts.

\paragraph{Baselines.}
We compare against nine existing methods with different input modalities.
PAct~\cite{liu2026pact} and PhysX-Anything~\cite{physxanything} generate an articulated object from a single image, and URDF-Anything+~\cite{wu2026urdfanythingplus} from an image and a mesh generated by Hunyuan3D~\cite{zhao2025hunyuan3d}. %
OmniPart~\cite{yang2025omnipart} generates a static object as per-part meshes from an image and a 2D part mask. FAMOS~\cite{qu2026famos} and URDF-Anything~\cite{li2026urdf} take the point cloud of the object observed from the input view and predict parts and joints on these points only.
ArtLLM~\cite{wang2026artllm} takes as input a point cloud sampled from a mesh, which is generated by Hunyuan3D in the original paper, and predicts the segmentation and articulation of this mesh. Articraft~\cite{zhou2026articraft} is a coding agent that writes the articulated object from an image within its agent harness.
Instruct-Particulate~\cite{li2026instructparticulate} is closest to our protocol, as it takes a 3D mesh, a kinematic condition and point prompts.

\input{tables/quantitative_comparison}
\input{tables/generated_part_comparison}
\input{tables/ablation}

\subsection{Evaluation protocol}
We evaluate on the Lightwheel dataset~\cite{simready2025}, which contains 243 high-quality articulated objects across 14 categories. It provides simulation-ready assets with realistic geometry, materials and complete interior structures. %

To match the inputs as closely as possible, we provide the baselines with the ground-truth part hierarchy and names, and with point prompts where possible. For PAct~\cite{liu2026pact}, the per-part 2D masks used for part mesh generation are obtained with its own vision-language prompts given the ground-truth point prompts on the visible surface. Instruct-Particulate and Articraft receive the ground-truth kinematic structure.
The methods that take a mesh as input, ArtLLM and Instruct-Particulate, receive the same Hunyuan3D-generated meshes.
Since not every baseline can benefit from this additional information, we also evaluate RealArt with all conditions predicted from the single input image, where the point cloud is predicted by VGGT-$\Omega$~\cite{wang2026vggtomega} from the input image, and the kinematic structure and point prompts by Codex (GPT-6 Astra, ultra effort).

\paragraph{Metrics.}
We follow the metrics of Instruct-Particulate~\cite{li2026instructparticulate} and refer to it for details. \emph{Part Match} reports the precision and recall of matched part pairs whose gIoU $\geq 0$. \emph{Rest-Pose Segmentation} and \emph{Articulated Geometry} evaluate the part meshes in the rest pose and with every movable joint at its upper limit, using the per-part generalized IoU (gIoU) and chamfer distance (PC), plus the mean IoU (mIoU) in the rest pose and the overall chamfer distance (OC) in the articulated state. \emph{Joint Axes} reports the axis angle error (AE) and location error (LE) of matched joints. We add \emph{Overall Geometry}, the gIoU between the whole generated and ground-truth meshes in the rest pose (OgIoU), which measures alignment with the observed 3D extent regardless of the part decomposition.

We call all parts that cannot be seen in the input image \emph{invisible parts}. They include parts on the object surface that face away from the camera, and internal parts that are enclosed by the outer structure of the object. We first evaluate all invisible parts together and then the internal parts separately, with two metrics.

\emph{Missing} counts the ground-truth parts that are not generated. We sample 100k surface points on both meshes. A part is missing when fewer than $10\%$ of its points have a generated point within $r\approx0.05$. The test is position-aware but ignores part labels.

\emph{Part Set Chamfer Distance} (PS-CD) measures the shape of the generated parts. Each part is represented by 4096 surface points, centered and not rescaled. We calculate the mean chamfer distance from each generated part to its nearest ground-truth part in the subset, and in the inverse direction, and average the two to get PS-CD. Missed ground-truth parts are matched to their nearest generated part.

\input{figures/fig_qualitative}

\subsection{Results}
We conduct both qualitative and quantitative experiments on the Lightwheel dataset~\cite{simready2025}. \Cref{tab:quantitative-comparison} compares RealArt with the baselines on the above metrics, and \Cref{tab:generated-part-comparison} focuses on measuring the plausibility of the invisible parts. \Cref{fig:qualitative} shows the qualitative comparison.

\paragraph{Alignment with the observed 3D extent.} RealArt obtains the highest OgIoU (0.946), which indicates that its generated objects best match the 3D extent of the real ones. Methods without a point-cloud input, including the coding agent Articraft, are clearly worse, because a single image does not determine the 3D extent of an object. Although RealArt observes only the partial point cloud of the input view, it also exceeds ArtLLM (0.926) and Instruct-Particulate (0.930), which sample their points from a complete mesh generated by Hunyuan3D~\cite{zhao2025hunyuan3d}.
With all conditions, including the partial point cloud, predicted from the single image, RealArt degrades gracefully, where the predicted point cloud lowers its OgIoU to 0.881, which remains above that of every image-only baseline.

\paragraph{Invisible and internal parts.} As shown in \cref{tab:generated-part-comparison}, RealArt generates almost every part that cannot be seen in the input image. It misses only one of the 405 invisible and one of the 174 internal ground-truth parts, whereas every baseline misses at least 13 invisible and 9 internal parts.
Methods that predict from a single image and segment only the generated surface, such as PhysX-Anything and URDF-Anything+, struggle to produce internal parts. %
Instruct-Particulate and ArtLLM articulate an existing mesh, so their internal parts depend entirely on the quality of the input mesh, and most 3D generators do not generate internal parts. RealArt instead generates internal parts explicitly from the kinematic condition.
This advantage is retained when the conditions are predicted from the input image. With the ground-truth kinematic condition and a predicted point cloud, RealArt misses only two invisible parts, nearly matching the result with all ground-truth conditions. With both conditions predicted, it misses 26, fewer than every baseline except Articraft, which receives the ground-truth part names and hierarchy.
Articraft also obtains the best PS-CD, since its primitive parts have clean shapes, but its overall geometry is far less accurate (OgIoU 0.764 in \cref{tab:quantitative-comparison}).
\paragraph{Parts and articulation.} RealArt has the highest part-match precision and recall (77.5\% and 76.8\%), the best rest-pose segmentation (gIoU 0.326) and the best articulated geometry (gIoU 0.308, OC 0.009), as well as the lowest axis location error (0.032). Its axis angle error (14.2$^\circ$) is behind only Articraft (9.8$^\circ$), which operates on clean 3D structures, whereas RealArt predicts the axes on its own, less clean generated structure. This shows that RealArt's accurate geometry carries over to the parts.

\input{figures/fig_kinematic_control}

\paragraph{Ablations.}
We ablate the two extra conditions of the conditional coarse structure generator by training it with different combinations of input conditions, followed by the same decoder and upsampler (\cref{tab:ablation}).

\emph{Partial point cloud.} The partial point cloud is essential for alignment with the observed 3D extent. Without the partial point cloud, the OgIoU drops from 0.946 to 0.669 and the rest-pose gIoU from 0.326 to $-0.148$, and the image-only model is similarly poor. The image-only model's low number of missing internal parts is misleading, since loosely placed interior volumes lead to poor overlap between ground-truth and generated parts.

\emph{Kinematic condition.} Without the kinematic condition, the visible geometry stays accurate, but more invisible parts are missing, and removing parts from the specification hardly removes them from the output. With it, RealArt follows the kinematic specification. We show an example of kinematic control in \cref{fig:kinematic-control}.

%% file: tables/quantitative_comparison.tex
\begin{table*}[tbp]
\centering
\small
\caption{
\textbf{Quantitative comparison}.
We compare against nine existing methods on the Lightwheel dataset~\cite{simready2025}.
Parenthesised marks: the point cloud and the kinematic condition predicted from the input image.
\faCamera: image; \faBraille: point cloud; \faSitemap: kinematic condition.
\#: partial point cloud observed from the input view only; ArtLLM and Instruct-Particulate take points sampled over the whole mesh.
FAMOS~\cite{qu2026famos} and URDF-Anything~\cite{li2026urdf} take only the visible point cloud and do not generate part geometry; they estimate joints for the observed points, so we report only their joint errors.
}%
\vspace{-0.1cm}
\label{tab:comparison-notextfix}%
\label{tab:quantitative-comparison}
\setlength{\tabcolsep}{4pt}
\renewcommand{\arraystretch}{1.12}
\resizebox{\linewidth}{!}{%
\begin{tabular}{@{}lcccccccccccccc@{}}
\toprule
 & \multicolumn{3}{c}{\textbf{Input}} & \textbf{Overall Geom.} & \multicolumn{2}{c}{\textbf{Part Match}} & \multicolumn{3}{c}{\textbf{Rest-Pose Seg.}} & \multicolumn{3}{c}{\textbf{Articulated Geom.}} & \multicolumn{2}{c}{\textbf{Joint Axes}} \\
\cmidrule(lr){2-4}\cmidrule(lr){5-5}\cmidrule(lr){6-7}\cmidrule(lr){8-10}\cmidrule(lr){11-13}\cmidrule(lr){14-15}
\textbf{Method} & \faCamera & \faBraille & \faSitemap & OgIoU$\uparrow$ & Prec.$\uparrow$ & Rec.$\uparrow$ & gIoU$\uparrow$ & PC$\downarrow$ & mIoU$\uparrow$ & gIoU$\uparrow$ & PC$\downarrow$ & OC$\downarrow$ & AE$\downarrow$ & LE$\downarrow$ \\
\midrule
OmniPart~\cite{yang2025omnipart} & \checkmark &  & \checkmark & $0.787$ & $44.6\%$ & $49.9\%$ & $-0.012$ & $0.146$ & $0.300$ & -- & -- & -- & -- & -- \\
PAct~\cite{liu2026pact} & \checkmark &  & \checkmark & $0.782$ & $50.6\%$ & $35.3\%$ & $-0.078$ & $0.154$ & $0.256$ & $-0.084$ & $0.201$ & $0.019$ & $37.5$ & $0.120$ \\
PhysX-Anything~\cite{physxanything} & \checkmark &  &  & $0.450$ & $20.3\%$ & $19.2\%$ & $-0.458$ & $0.247$ & $0.093$ & $-0.459$ & $0.334$ & $0.064$ & $38.8$ & $0.123$ \\

URDF-Anything+~\cite{wu2026urdfanythingplus} & \checkmark &  &  & $0.614$ & $\underline{70.7\%}$ & $23.9\%$ & $-0.133$ & $0.259$ & $0.260$ & $-0.138$ & $0.305$ & $0.033$ & $50.4$ & $0.128$ \\
URDF-Anything\cite{li2026urdf} &  & \checkmark &  & -- & -- & -- & -- & -- & -- & -- & -- & -- & $55.5$ & $0.249$ \\
FAMOS~\cite{qu2026famos} &  & \checkmark &  & -- & -- & -- & -- & -- & -- & -- & -- & -- & $50.8$ & $0.109$ \\
ArtLLM~\cite{wang2026artllm} & \checkmark & \checkmark &  & $0.926$ & $60.0\%$ & $31.9\%$ & $-0.035$ & $0.204$ & $0.319$ & $-0.042$ & $0.273$ & $0.018$ & $40.8$ & $0.119$ \\
Articraft~\cite{zhou2026articraft} & \checkmark &  & \checkmark & $0.764$ & $44.6\%$ & $44.6\%$ & $-0.019$ & $0.047$ & $0.293$ & $-0.028$ & $0.080$ & $0.011$ & $\mathbf{9.8}$ & $0.052$ \\
Instruct-Particulate~\cite{li2026instructparticulate} & \checkmark & \checkmark & \checkmark & $\underline{0.930}$ & $68.6\%$ & $\underline{64.6\%}$ & $\underline{0.171}$ & $0.056$ & $\underline{0.372}$ & $\underline{0.161}$ & $0.086$ & $\underline{0.011}$ & $15.3$ & $0.050$ \\
RealArt & \checkmark & (\#) & (\checkmark) & $0.881$ & $57.2\%$ & $55.4\%$ & $0.080$ & $0.082$ & $0.331$ & $0.066$ & $0.129$ & $0.013$ & $18.6$ & $\underline{0.047}$ \\
RealArt & \checkmark & (\#) & \checkmark & $0.884$ & $60.9\%$ & $59.2\%$ & $0.156$ & $\underline{0.032}$ & $0.350$ & $0.142$ & $\underline{0.078}$ & $0.012$ & $16.2$ & $0.048$ \\
RealArt & \checkmark & \# & \checkmark & $\mathbf{0.946}$ & $\mathbf{77.5\%}$ & $\mathbf{76.8\%}$ & $\mathbf{0.326}$ & $\mathbf{0.016}$ & $\mathbf{0.441}$ & $\mathbf{0.308}$ & $\mathbf{0.063}$ & $\mathbf{0.009}$ & $\underline{14.2}$ & $\mathbf{0.032}$ \\

\bottomrule
\end{tabular}%
}
\end{table*}

%% file: tables/generated_part_comparison.tex
\begin{table}[tbp]
\centering
\small
\caption{\textbf{Evaluation of invisible part generation} on Lightwheel~\cite{simready2025} (405 invisible ground-truth parts, 174 of them internal). \textit{Miss.} denotes the number of missing parts. \textit{PS-CD} denotes the Part Set Chamfer Distance (\cref{sec:experimental_setup}). --: not applicable, as the method generates no part geometry.}
\label{tab:generated-part-comparison}
\setlength{\tabcolsep}{4pt}
\begin{tabular}{@{}lcccc@{}}
\toprule
Method & \multicolumn{2}{c}{Invisible} & \multicolumn{2}{c}{Internal} \\
\cmidrule(lr){2-3}\cmidrule(lr){4-5}
 & Miss.$\downarrow$ & PS-CD$\downarrow$ & Miss.$\downarrow$ & PS-CD$\downarrow$ \\
\midrule
OmniPart~\cite{yang2025omnipart} & 49 & 2.33 & 37 & 3.74 \\
PAct~\cite{liu2026pact} & 57 & 2.77 & 50 & 5.21 \\
PhysX-Anything~\cite{physxanything} & 115 & 2.55 & 86 & 3.71 \\
URDF-Anything+~\cite{wu2026urdfanythingplus} & 45 & 3.08 & 33 & 5.85 \\
URDF-Anything~\cite{li2026urdf} & -- & -- & -- & -- \\
FAMOS~\cite{qu2026famos} & -- & -- & -- & -- \\
ArtLLM~\cite{wang2026artllm} & 47 & 2.57 & 46 & 4.59 \\
Instruct-Particulate~\cite{li2026instructparticulate} & 98 & 2.33 & 96 & 5.51 \\

Articraft~\cite{zhou2026articraft} & 13 & \textbf{1.86} & \underline{9} & \textbf{1.09} \\
RealArt (pred.\ inputs) & 26 & 2.22 & 24 & 2.99 \\
RealArt (pred.\ points) & \underline{2} & 2.19 & \textbf{1} & 2.29 \\
RealArt & \textbf{1} & \underline{2.06} & \textbf{1} & \underline{2.14} \\
\bottomrule
\end{tabular}
\vspace{-0.3cm}
\end{table}

%% file: tables/ablation.tex
\begin{table*}[t]
\centering
\small
\caption{\textbf{Ablation of the conditions of the coarse structure generator} on Lightwheel~\cite{simready2025}. Each generator is followed by the same decoder and upsampler as RealArt. Missing should be read with the geometry columns: for the image-only model, loosely placed interior volumes hide missing parts while the visible geometry is lost (low OgIoU). Metrics as in \cref{tab:quantitative-comparison,tab:generated-part-comparison}.}
\label{tab:ablation}
\setlength{\tabcolsep}{4pt}
\begin{tabular}{@{}lccccccccc@{}}
\toprule
 & \textbf{Overall Geom.} & \multicolumn{3}{c}{\textbf{Rest-Pose Seg.}} & \multicolumn{3}{c}{\textbf{Articulated Geom.}} & \multicolumn{2}{c}{\textbf{Missing}} \\
\cmidrule(lr){2-2}\cmidrule(lr){3-5}\cmidrule(lr){6-8}\cmidrule(lr){9-10}
\textbf{Configuration} & OgIoU$\uparrow$ & gIoU$\uparrow$ & PC$\downarrow$ & mIoU$\uparrow$ & gIoU$\uparrow$ & PC$\downarrow$ & OC$\downarrow$ & Invisible$\downarrow$ & Internal$\downarrow$ \\
\midrule
RealArt w/ only image & $0.666$ & $-0.234$ & $0.151$ & $0.197$ & $-0.241$ & $0.231$ & $0.023$ & \underline{10} & \textbf{1} \\
RealArt w/o kinematic condition & $\mathbf{0.947}$ & $\underline{0.318}$ & $\underline{0.019}$ & $\underline{0.438}$ & $\underline{0.301}$ & $\underline{0.069}$ & $\underline{0.010}$ & 11 & 11 \\
RealArt w/o partial point cloud & $0.669$ & $-0.148$ & $0.130$ & $0.232$ & $-0.158$ & $0.195$ & $0.022$ & 22 & \underline{6} \\
RealArt & $\underline{0.946}$ & $\mathbf{0.326}$ & $\mathbf{0.016}$ & $\mathbf{0.441}$ & $\mathbf{0.308}$ & $\mathbf{0.063}$ & $\mathbf{0.009}$ & \textbf{1} & \textbf{1} \\
\bottomrule
\end{tabular}
\end{table*}

%% file: figures/fig_qualitative.tex
\begin{figure*}[t]
\centering
\includegraphics[width=\linewidth]{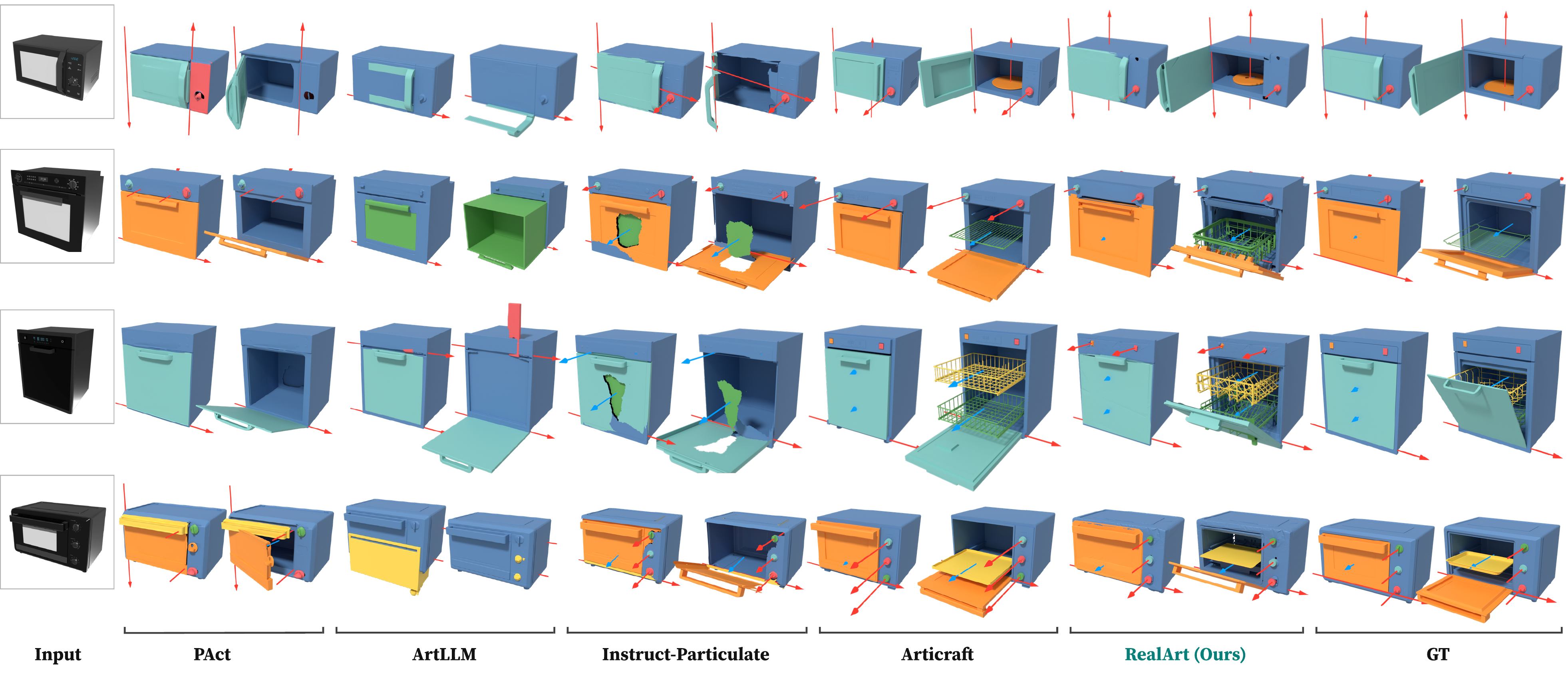}
\caption{\textbf{Qualitative comparison} on Lightwheel~\cite{simready2025}. Input: the condition image with the partial point cloud sampled on the ground-truth mesh surface. For each method, the object is shown in the rest and articulated poses. RealArt recovers internal parts such as racks and trays and matches the extent of the ground truth, whereas most baselines omit internal parts or distort the overall shape.}
\label{fig:qualitative}
\end{figure*}

%% file: figures/fig_kinematic_control.tex
\begin{figure*}[t]
\centering
\includegraphics[width=\linewidth]{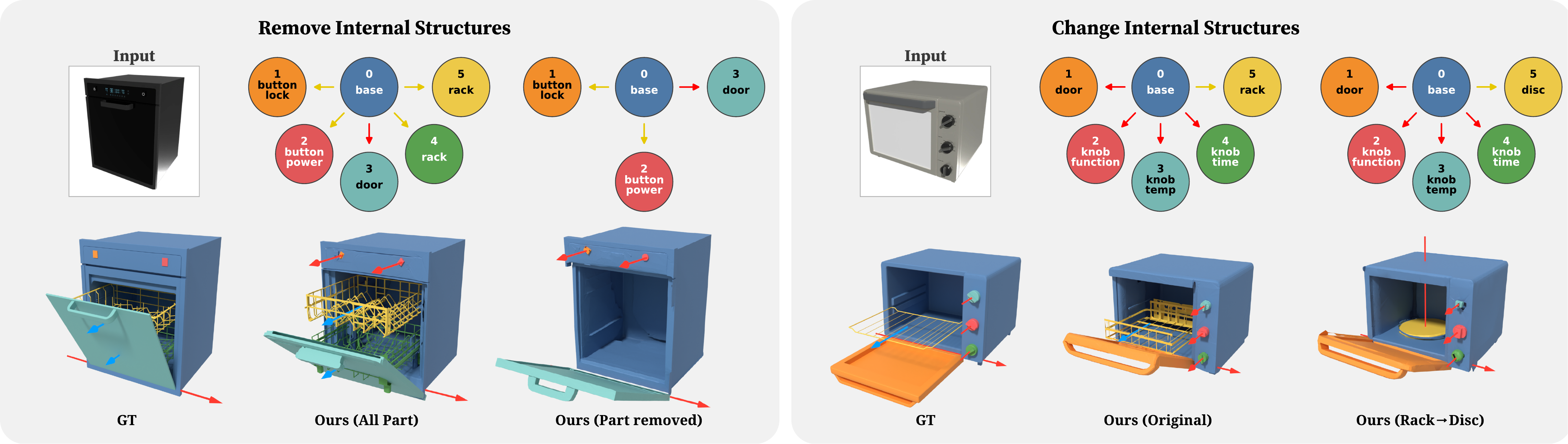}
\caption{\textbf{Kinematic control of hidden parts.} Input: the condition image with the partial point cloud sampled on the ground-truth mesh surface and the kinematic specification as a part graph. \emph{Left:} removing the two racks from the specification of a dishwasher removes them from the generated object, while the visible geometry stays unchanged. \emph{Right:} replacing the rack of a toaster oven with a disc in the specification generates a disc in its place. The same observation thus yields articulated objects with different internal parts.}
\label{fig:kinematic-control}
\vspace{-0.2cm}
\end{figure*}

%% file: sec/6_conclusion_discussion.tex
\section{Discussion}
\label{sec:conclusion}

\paragraph{Conclusion.}
We presented RealArt, which reconstructs articulated objects from a single image by combining reconstruction of the observed geometry with generation of the unseen parts. A partial point cloud anchors the object to its 3D extent, and a kinematic condition states which parts it has, including internal ones. RealArt matches the observed extent better than all compared methods.

\paragraph{Limitations and future work.}
The generated internal parts are plausible rather than exact, very small parts such as buttons are refined less reliably, and heavy occlusion leaves the 3D extent less constrained. An inaccurate point cloud also harms the reconstruction. Since the partial point cloud provides a shortcut to correct and detailed geometry, exploring whether the surface point cloud carries information about internal structures is promising.

%% file: main.bib
@string{neurips = {NeurIPS}}

@string{siggraphasia = {SIGGRAPH Asia}}

@string{corl = {CoRL}}

@String(CVPR= {IEEE Conf. Comput. Vis. Pattern Recog.})

@String(ICCV= {Int. Conf. Comput. Vis.})

@String(ICLR = {Int. Conf. Learn. Represent.})

@String(CVPR  = {CVPR})

@String(ICCV  = {ICCV})

@String(ICLR  = {ICLR})

@article{chang2025reconviagen,
        title={ReconViaGen: Towards Accurate Multi-view 3D Object Reconstruction via Generation},
        author={Chang, Jiahao and Ye, Chongjie and Wu, Yushuang and Chen, Yuantao and Zhang, Yidan and Luo, Zhongjin and Li, Chenghong and Zhi, Yihao and Han, Xiaoguang},
        journal={arXiv preprint arXiv:2510.23306},
        year={2025}
}

@misc{simready2025,
  title={SimReady: Simulation-Ready 3D Assets},
  author={{Lightwheel}},
  howpublished={\url{https://simready.com/}},
  year={2025},
  note={Accessed: 2025}
}

@inproceedings{liusingapo,
  title={{SINGAPO}: Single Image Controlled Generation of Articulated Parts in Objects},
  author={Liu, Jiayi and Iliash, Denys and Chang, Angel X and Savva, Manolis and Amiri, Ali Mahdavi},
  booktitle=iclr,
  year={2025}
}

@article{liu2026pact,
  title={{PAct}: Part-Decomposed Single-View Articulated Object Generation},
  author={Liu, Qingming and Yao, Xinyue and Zhang, Shuyuan and Deng, Yueci and Liu, Guiliang and Liu, Zhen and Jia, Kui},
  journal={arXiv preprint arXiv:2602.14965},
  year={2026}
}

@inproceedings{physxanything,
  title={PhysX-Anything: Simulation-Ready Physical 3D Assets from Single Image},
  author={Cao, Ziang and Hong, Fangzhou and Chen, Zhaoxi and Pan, Liang and Liu, Ziwei},
  booktitle=cvpr,
  year={2026}
}

@inproceedings{wang2026artllm,
  title={{ArtLLM}: Generating Articulated Assets via {3D} {LLM}},
  author={Wang, Penghao and Xie, Siyuan and Yan, Hongyu and Yang, Xianghui and Huang, Jingwei and Guo, Chunchao and Gu, Jiayuan},
  booktitle=cvpr,
  year={2026}
}

@article{yang2025omnipart,
  title={{OmniPart}: Part-Aware 3D Generation with Semantic Decoupling and Structural Cohesion},
  author={Yang, Yunhan and Zhou, Yufan and Guo, Yuan-Chen and Zou, Zi-Xin and Huang, Yukun and Liu, Ying-Tian and Xu, Hao and Liang, Ding and Cao, Yan-Pei and Liu, Xihui},
  journal={arXiv preprint arXiv:2507.06165},
  year={2025}
}

@article{qu2026famos,
  title={{FAMOS}: Feed-Forward {3D} Articulation Modeling from Sparse Observations},
  author={Qu, Kevin and Sun, Tao and Viola, Massimiliano and Zhu, Liyuan and Zhou, Zhizhuo and Sarkar, Sayan Deb and Schindler, Konrad and Armeni, Iro},
  journal={arXiv preprint arXiv:2609.20817},
  year={2026}
}

@inproceedings{xiang2020sapien,
  title     = {{SAPIEN}: A SimulAted Part-based Interactive ENvironment},
  author    = {Xiang, Fanbo and Qin, Yuzhe and Mo, Kaichun and Xia, Yikuan and Zhu, Hao and Liu, Fangchen and Liu, Minghua and Jiang, Hanxiao and Yuan, Yifu and Wang, He and Yi, Li and Chang, Angel X. and Guibas, Leonidas J. and Su, Hao},
  booktitle = {Proceedings of the IEEE/CVF Conference on Computer Vision and Pattern Recognition (CVPR)},
  year      = {2020}
}

@inproceedings{zhou2026articraft,
  title     = {Articraft: An Agentic System for Scalable Articulated 3D Asset Generation},
  author    = {Zhou, Matt and Li, Ruining and Lyu, Xiaoyang and Song, Zhaomou and Huang, Zhening and Zheng, Chuanxia and Rupprecht, Christian and Vedaldi, Andrea and Wu, Shangzhe},
  booktitle = {NeurIPS},
  year      = {2026}
}

@article{hunyuan3d2026hy3dbench,
  title={{HY3D-Bench}: Generation of {3D} Assets},
  author={{Team Hunyuan3D} and Zhang, Bowen and Guo, Chunchao and Guo, Dongyuan and Liu, Haolin and Yan, Hongyu and Shi, Huiwen and Yu, Jiaao and Xu, Jiachen and Huang, Jingwei and Li, Kunhong and Wang, Lifu and Linus and Wang, Penghao and Lin, Qingxiang and Tang, Ruining and Yang, Xianghui and Li, Yang and Guan, Yirui and Zhao, Yunfei and Yang, Yunhan and Lai, Zeqiang and Liang, Zhihao and Zhao, Zibo},
  journal={arXiv preprint arXiv:2602.03907},
  year={2026}
}

@inproceedings{grutopia,
    title={GRUtopia: Dream General Robots in a City at Scale},
    author={Wang, Hanqing and Chen, Jiahe and Huang, Wensi and Ben, Qingwei and Wang, Tai and Mi, Boyu and Huang, Tao and Zhao, Siheng and Chen, Yilun and Yang, Sizhe and Cao, Peizhou and Yu, Wenye and Ye, Zichao and Li, Jialun and Long, Junfeng and Wang, ZiRui and Wang, Huiling and Zhao, Ying and Tu, Zhongying and Qiao, Yu and Lin, Dahua and Pang Jiangmiao},
    year={2024},
    booktitle={arXiv},
}

@inproceedings{xiang2025structured,
  title={Structured 3d latents for scalable and versatile 3d generation},
  author={Xiang, Jianfeng and Lv, Zelong and Xu, Sicheng and Deng, Yu and Wang, Ruicheng and Zhang, Bowen and Chen, Dong and Tong, Xin and Yang, Jiaolong},
  booktitle={2025 IEEE/CVF Conference on Computer Vision and Pattern Recognition (CVPR)},
  pages={21469--21480},
  year={2025},
  organization={IEEE}
}

@article{li2026instructparticulate,
  title   = {{Instruct-Particulate}: Scaling Feed-Forward 3D Object Articulation with Kinematic Control},
  author  = {Li, Ruining and Yao, Yuxin and Zhou, Matt and Zheng, Chuanxia and Rupprecht, Christian and Lasenby, Joan and Wu, Shangzhe and Vedaldi, Andrea},
  journal = {arXiv preprint arXiv:2606.14699},
  year    = {2026}
}

@inproceedings{liu2025partfield,
  title     = {{PartField}: Learning {3D} Feature Fields for Part Segmentation and Beyond},
  author    = {Liu, Minghua and Uy, Mikaela Angelina and Xiang, Donglai and Su, Hao and Fidler, Sanja and Sharp, Nicholas and Gao, Jun},
  booktitle = ICCV,
  year      = {2025}
}

@inproceedings{ding2026fullpart,
  title={Fullpart: Generating each 3d part at full resolution},
  author={Ding, Lihe and Dong, Shaocong and Li, Yaokun and Gao, Chenjian and Chen, Xiao and Han, Rui and Kuang, Yihao and Zhang, Hong and Huang, Bo and Huang, Zhanpeng and others},
  booktitle={International Conference on Learning Representations},
  volume={2026},
  pages={45856--45876},
  year={2026}
}

@inproceedings{radford2021learning,
  title={Learning transferable visual models from natural language supervision},
  author={Radford, Alec and Kim, Jong Wook and Hallacy, Chris and Ramesh, Aditya and Goh, Gabriel and Agarwal, Sandhini and Sastry, Girish and Askell, Amanda and Mishkin, Pamela and Clark, Jack and others},
  booktitle={International conference on machine learning},
  pages={8748--8763},
  year={2021},
  organization={PmLR}
}

@article{li2026urdf,
  title={Urdf-anything: Constructing articulated objects with 3d multimodal language model},
  author={Li, Zhe and Bai, Xiang and Zhang, Jieyu and Wu, Zhuangzhe and Xu, Che and Li, Ying and Hou, Chengkai and Zhang, Shanghang},
  journal={Advances in Neural Information Processing Systems},
  volume={38},
  pages={94974--95002},
  year={2026}
}

@inproceedings{wang2026vggt,
  title={Vggt: Visual geometry grounded transformer},
  author={Wang, Jianyuan and Chen, Minghao and Karaev, Nikita and Vedaldi, Andrea and Rupprecht, Christian and Novotny, David},
  booktitle={2025 IEEE/CVF Conference on Computer Vision and Pattern Recognition (CVPR)},
  pages={5294--5306},
  year={2025},
  organization={IEEE}
}

@inproceedings{wang2026vggtomega,
  title     = {{VGGT-$\Omega$}},
  author    = {Jianyuan Wang and Minghao Chen and Shangzhan Zhang and Nikita Karaev and Johannes Sch{\"o}nberger and Patrick Labatut and Piotr Bojanowski and David Novotny and Andrea Vedaldi and Christian Rupprecht},
  booktitle = {Proceedings of the IEEE/CVF Conference on Computer Vision and Pattern Recognition (CVPR)},
  year      = {2026}
}

@article{lin2025depth,
  title={Depth anything 3: Recovering the visual space from any views},
  author={Lin, Haotong and Chen, Sili and Liew, Junhao and Chen, Donny Y and Li, Zhenyu and Shi, Guang and Feng, Jiashi and Kang, Bingyi},
  journal={arXiv preprint arXiv:2511.10647},
  year={2025}
}

@article{mildenhall2021nerf,
  title={Nerf: Representing scenes as neural radiance fields for view synthesis},
  author={Mildenhall, Ben and Srinivasan, Pratul P and Tancik, Matthew and Barron, Jonathan T and Ramamoorthi, Ravi and Ng, Ren},
  journal={Communications of the ACM},
  volume={65},
  number={1},
  pages={99--106},
  year={2021},
  publisher={ACM, New York, NY, USA}
}

@article{kerbl20233d,
  title={3d gaussian splatting for real-time radiance field rendering.},
  author={Kerbl, Bernhard and Kopanas, Georgios and Leimk{\"u}hler, Thomas and Drettakis, George and others},
  journal={ACM Trans. Graph.},
  volume={42},
  number={4},
  pages={139--1},
  year={2023}
}

@inproceedings{xiang2026native,
  title={Native and compact structured latents for 3d generation},
  author={Xiang, Jianfeng and Chen, Xiaoxue and Xu, Sicheng and Wang, Ruicheng and Lv, Zelong and Deng, Yu and Zhu, Hongyuan and Dong, Yue and Zhao, Hao and Yuan, Nicholas Jing and others},
  booktitle={Proceedings of the IEEE/CVF Conference on Computer Vision and Pattern Recognition},
  pages={14419--14429},
  year={2026}
}

@article{zhao2025hunyuan3d,
  title={Hunyuan3d 2.0: Scaling diffusion models for high resolution textured 3d assets generation},
  author={Zhao, Zibo and Lai, Zeqiang and Lin, Qingxiang and Zhao, Yunfei and Liu, Haolin and Yang, Shuhui and Feng, Yifei and Yang, Mingxin and Zhang, Sheng and Yang, Xianghui and others},
  journal={arXiv preprint arXiv:2501.12202},
  year={2025}
}

@inproceedings{yang2026holopart,
  title={Holopart: Generative 3d part amodal segmentation},
  author={Yang, Yunhan and Guo, Yuanchen and Huang, Yukun and Zou, Zi-Xin and Yu, Zhipeng and Li, Yangguang and Cao, Yanpei and Liu, Xihui},
  booktitle={International Conference on Learning Representations},
  volume={2026},
  pages={52657--52678},
  year={2026}
}

@article{yan2025x,
  title={X-part: high fidelity and structure coherent shape decomposition},
  author={Yan, Xinhao and Xu, Jiachen and Li, Yang and Ma, Changfeng and Yang, Yunhan and Wang, Chunshi and Zhao, Zibo and Lai, Zeqiang and Zhao, Yunfei and Chen, Zhuo and others},
  journal={arXiv preprint arXiv:2509.08643},
  year={2025}
}

@article{wang2026artic,
  title={Artic-O: End-to-End Articulated Object Reconstruction via Latent Geometry Learning},
  author={Wang, Xuyang and Li, Zhenyu and Ding, Jian and Slim, Habib and Wonka, Peter and Li, Hongdong and Elhoseiny, Mohamed},
  journal={arXiv preprint arXiv:2606.21938},
  year={2026}
}

@article{dai2026freeartgs,
  title={FreeArtGS: Articulated Gaussian Splatting Under Free-moving Scenario},
  author={Dai, Hang and Fan, Hongwei and Zhang, Han and Wu, Duojin and Zhang, Jiyao and Dong, Hao},
  journal={arXiv preprint arXiv:2603.22102},
  year={2026}
}

@inproceedings{li2026particulate,
  title     = {Particulate: Feed-Forward 3D Object Articulation},
  author    = {Li, Ruining and Yao, Yuxin and Zheng, Chuanxia and Rupprecht, Christian and Lasenby, Joan and Wu, Shangzhe and Vedaldi, Andrea},
  booktitle = {CVPR},
  year      = {2026}
}

@InProceedings{Xia_2026_CVPR,
    author    = {Xia, Jiatong and Duan, Zicheng and van den Hengel, Anton and Liu, Lingqiao},
    title     = {Points-to-3D: Structure-Aware 3D Generation with Point Cloud Priors},
    booktitle = {Proceedings of the IEEE/CVF Conference on Computer Vision and Pattern Recognition (CVPR)},
    month     = {June},
    year      = {2026},
    pages     = {19928-19939}
}

@article{yang2026physforge,
  title={Physforge: Generating physics-grounded 3d assets for interactive virtual world},
  author={Yang, Yunhan and Wang, Chunshi and Ye, Junliang and Li, Yang and Chen, Zanxin and Huang, Zehuan and Mu, Yao and Chen, Zhuo and Guo, Chunchao and Liu, Xihui},
  journal={arXiv preprint arXiv:2605.05163},
  year={2026}
}

@inproceedings{pan2023aria,
  title={Aria digital twin: A new benchmark dataset for egocentric 3d machine perception},
  author={Pan, Xiaqing and Charron, Nicholas and Yang, Yongqian and Peters, Scott and Whelan, Thomas and Kong, Chen and Parkhi, Omkar and Newcombe, Richard and Ren, Yuheng Carl},
  booktitle={2023 IEEE/CVF International Conference on Computer Vision (ICCV)},
  pages={20076--20086},
  year={2023},
  organization={IEEE}
}

@misc{simeoni2025dinov3,
      title={DINOv3}, 
      author={Oriane Siméoni and Huy V. Vo and Maximilian Seitzer and Federico Baldassarre and Maxime Oquab and Cijo Jose and Vasil Khalidov and Marc Szafraniec and Seungeun Yi and Michaël Ramamonjisoa and Francisco Massa and Daniel Haziza and Luca Wehrstedt and Jianyuan Wang and Timothée Darcet and Théo Moutakanni and Leonel Sentana and Claire Roberts and Andrea Vedaldi and Jamie Tolan and John Brandt and Camille Couprie and Julien Mairal and Hervé Jégou and Patrick Labatut and Piotr Bojanowski},
      year={2025},
      eprint={2508.10104},
      archivePrefix={arXiv},
      primaryClass={cs.CV},
      url={https://arxiv.org/abs/2508.10104}, 
}

@article{li2025triposg,
  title={Triposg: High-fidelity 3d shape synthesis using large-scale rectified flow models},
  author={Li, Yangguang and Zou, Zi-Xin and Liu, Zexiang and Wang, Dehu and Liang, Yuan and Yu, Zhipeng and Liu, Xingchao and Guo, Yuan-Chen and Liang, Ding and Ouyang, Wanli and others},
  journal={IEEE Transactions on Pattern Analysis and Machine Intelligence},
  year={2025},
  publisher={IEEE}
}

@article{lin2026partcrafter,
  title={Partcrafter: Structured 3d mesh generation via compositional latent diffusion transformers},
  author={Lin, Yuchen and Lin, Chenguo and Pan, Panwang and Yan, Honglei and Yiqiang, Feng and Mu, Yadong and Fragkiadaki, Katerina},
  journal={Advances in Neural Information Processing Systems},
  volume={38},
  pages={35387--35415},
  year={2026}
}

@inproceedings{luo2025physpart,
  title={Physpart: Physically plausible part completion for interactable objects},
  author={Luo, Rundong and Geng, Haoran and Deng, Congyue and Li, Puhao and Wang, Zan and Jia, Baoxiong and Guibas, Leonidas and Huang, Siyuan},
  booktitle={2025 IEEE International Conference on Robotics and Automation (ICRA)},
  pages={12386--12393},
  year={2025},
  organization={IEEE}
}

@article{li2024dragapart,
  title     = {DragAPart: Learning a Part-Level Motion Prior for Articulated Objects},
  author    = {Li, Ruining and Zheng, Chuanxia and Rupprecht, Christian and Vedaldi, Andrea},
  journal   = {arXiv preprint arXiv:2403.15382},
  year      = {2024}
}

@article{li2024puppetmaster,
  title     = {Puppet-Master: Scaling Interactive Video Generation as a Motion Prior for Part-Level Dynamics},
  author    = {Li, Ruining and Zheng, Chuanxia and Rupprecht, Christian and Vedaldi, Andrea},
  journal   = {arXiv preprint arXiv:2408.04631},
  year      = {2024}
}

@inproceedings{liu2023partslip,
    title={{PartSLIP}: Low-Shot Part Segmentation for 3D Point Clouds via Pretrained Image-Language Models},
    author={Liu, Minghua and Zhu, Yinhao and Cai, Hong and Han, Shizhong and Ling, Zhan and Porikli, Fatih and Su, Hao},
    booktitle=cvpr,
    year={2023}
  }

@article{lu2025dreamart,
  title={{DreamArt}: Generating Interactable Articulated Objects from a Single Image},
  author={Lu, Ruijie and Liu, Yu and Tang, Jiaxiang and Ni, Junfeng and Wang, Yuxiang and Wan, Diwen and Zeng, Gang and Chen, Yixin and Huang, Siyuan},
  journal={arXiv preprint arXiv:2507.05763},
  year={2025}
}

@inproceedings{chen2024urdformer,
  title={{URDFormer}: A Pipeline for Constructing Articulated Simulation Environments from Real-World Images},
  author={Chen, Zoey and Walsman, Aaron and Memmel, Marius and Mo, Kaichun and Fang, Alex and Vemuri, Karthikeya and Wu, Alan and Fox, Dieter and Gupta, Abhishek},
  booktitle={RSS},
  year={2024}
}

@inproceedings{mandi2025real2code,
  title={{Real2Code}: Reconstruct Articulated Objects via Code Generation},
  author={Mandi, Zhao and Weng, Yijia and Bauer, Dominik and Song, Shuran},
  booktitle=iclr,
  year={2025}
}

@inproceedings{cao2025physx3d,
  title={{PhysX-3D}: Physical-Grounded {3D} Asset Generation},
  author={Cao, Ziang and Chen, Zhaoxi and Pan, Liang and Liu, Ziwei},
  booktitle=NeurIPS,
  year={2025}
}

@inproceedings{chen2025freeart3d,
  title={{FreeArt3D}: Training-Free Articulated Object Generation using 3D Diffusion},
  author={Chen, Chuhao and Liu, Isabella and Wei, Xinyue and Su, Hao and Liu, Minghua},
  booktitle=SIGGRAPHAsia,
  year={2025}
}

@inproceedings{lei2023nap,
  title={NAP: Neural 3D Articulation Prior},
  author={Lei, Jiahui and Deng, Congyue and Shen, William B and Guibas, Leonidas J and Daniilidis, Kostas},
  booktitle=NeurIPS,
  year={2023}
}

@article{wu2026urdfanythingplus,
  title={{URDF-Anything+}: End-to-End Generation for Simulation-Ready Articulated Assets},
  author={Wu, Zhuangzhe and Xin, Yue and Hou, Chengkai and Chen, Minghao and Lyu, Yaoxu and Zhang, Jieyu and Zhang, Shanghang},
  journal={arXiv preprint arXiv:2603.14010},
  year={2026}
}

@inproceedings{wu2025dipo,
  title={{DIPO}: Dual-State Images Controlled Articulated Object Generation Powered by Diverse Data},
  author={Wu, Ruiqi and Wang, Xinjie and Liu, Liu and Guo, Chunle and Qiu, Jiaxiong and Li, Chongyi and Huang, Lichao and Su, Zhizhong and Cheng, Ming-Ming},
  booktitle=NeurIPS,
  year={2025}
}

@inproceedings{qiu2025articulate,
  title={{Articulate AnyMesh}: Open-vocabulary 3D Articulated Objects Modeling},
  author={Qiu, Xiaowen and Yang, Jincheng and Wang, Yian and Chen, Zhehuan and Wang, Yufei and Wang, Tsun-Hsuan and Xian, Zhou and Gan, Chuang},
  booktitle=CoRL,
  year={2025}
}

@article{yang2024sampart3d,
  title={{SAMPart3D}: Segment Any Part in 3D Objects},
  author={Yang, Yunhan and Huang, Yukun and Guo, Yuan-Chen and Lu, Liangjun and Wu, Xiaoyang and Lam, Edmund Y and Cao, Yan-Pei and Liu, Xihui},
  journal={arXiv preprint arXiv:2411.07184},
  year={2024}
}

@inproceedings{liu2023paris,
  title={{PARIS}: Part-level Reconstruction and Motion Analysis for Articulated Objects},
  author={Liu, Jiayi and Mahdavi-Amiri, Ali and Savva, Manolis},
  booktitle=iccv,
  year={2023}
}

@article{liu2025videoartgs,
  title={{VideoArtGS}: Building digital twins of articulated objects from monocular video},
  author={Liu, Yu and Jia, Baoxiong and Lu, Ruijie and Gan, Chuyue and Chen, Huayu and Ni, Junfeng and Zhu, Song-Chun and Huang, Siyuan},
  journal={arXiv preprint arXiv:2509.17647},
  year={2025}
}

@inproceedings{song2024reacto,
  title={Reacto: Reconstructing articulated objects from a single video},
  author={Song, Chaoyue and Wei, Jiacheng and Foo, Chuan Sheng and Lin, Guosheng and Liu, Fayao},
  booktitle=cvpr,
  year={2024}
}
